%% file: main.tex
\documentclass[10pt,twocolumn,letterpaper]{article}

\usepackage[pagenumbers]{cvpr} 

\input{preamble}

\definecolor{cvprblue}{rgb}{0.21,0.49,0.74}
\usepackage[pagebackref,breaklinks,colorlinks,allcolors=cvprblue]{hyperref}

\def\confName{CVPR}
\def\confYear{2027}

\title{PixWorld4D: Unified Video Generation and 4D Reconstruction through \\Gaussian Transport}

\author{%
Minchao Jiang\textsuperscript{1,2,3,*}\quad Yuechuan Pu\textsuperscript{3,*}\quad Hao Li\textsuperscript{3}\quad Shuangkang Fang\textsuperscript{4}\\
Teng Chen\textsuperscript{3}\quad Cheng Chi\textsuperscript{3}\quad Qizeng Jia\textsuperscript{3}\quad Bing Wang\textsuperscript{3,\textdagger}\\
Guang Chen\textsuperscript{3}\quad Hangjun Ye\textsuperscript{3}\quad Xiaoxuan Ma\textsuperscript{5}\quad Wentao Zhu\textsuperscript{2,4,\ding{41}}\\[4pt]
{\normalsize \textsuperscript{1}Shanghai Jiao Tong University\quad \textsuperscript{2}Eastern Institute of Technology, Ningbo\quad \textsuperscript{3}Xiaomi EV}\\
{\normalsize \textsuperscript{4}Ningbo Institute of Digital Twin\quad \textsuperscript{5}Carnegie Mellon University}%
}

\begin{document}
\maketitle
\input{fig/teaser}
\begingroup
\renewcommand{\thefootnote}{}
\footnotetext{\textsuperscript{*}Equal contribution\quad \textsuperscript{\textdagger}Project lead\quad \textsuperscript{\ding{41}}Corresponding author}
\endgroup
\input{sec/0_abstract}

\input{sec/1_intro}
\input{fig/method_overview}
\input{sec/2_related_work}
\input{sec/3_method}
\input{sec/4_experiments}
\input{sec/5_conclusion}

{
    \small
    \bibliographystyle{ieeenat_fullname}
    \bibliography{main}
}

\newcommand{\mainpaperref}[2]{\ref{#1}}
\input{sec/X_suppl}

\end{document}

%% file: preamble.tex
\usepackage{array}
\usepackage{hhline}
\usepackage{multirow}
\usepackage{pifont}

\usepackage{stfloats} 
\usepackage{cuted} 

\usepackage{currfile} 

\usepackage{caption} 

\input{figures_preamble}

%% file: figures_preamble.tex
\usepackage{tikz}
\usetikzlibrary{positioning,arrows.meta,fit,calc,backgrounds,decorations.pathreplacing,shapes.geometric}

\definecolor{bpOurs}{RGB}{0,114,178}      
\definecolor{bpPrior}{RGB}{213,94,0}      
\definecolor{bpData}{RGB}{0,158,115}      
\definecolor{bpAccent}{RGB}{230,159,0}    
\definecolor{bpGray}{RGB}{110,110,110}    
\definecolor{bpLight}{RGB}{238,238,238}   
\colorlet{bpOursFill}{bpOurs!18}
\colorlet{bpPriorFill}{bpPrior!15}
\colorlet{bpDataFill}{bpData!15}

\tikzset{
  bp/base/.style   ={draw=black!70, line width=0.5pt, rounded corners=2pt, align=center,
                     font=\sffamily\scriptsize, minimum height=0.6cm, inner sep=3pt},
  bp/module/.style ={bp/base, fill=white},
  bp/frozen/.style ={bp/base, fill=bpLight, draw=bpGray, text=black!80},
  bp/ours/.style   ={bp/base, fill=bpOursFill, draw=bpOurs, line width=0.7pt},
  bp/prior/.style  ={bp/base, fill=bpPriorFill, draw=bpPrior},
  bp/data/.style   ={bp/base, fill=bpDataFill, draw=bpData},
  bp/todo/.style   ={bp/base, dashed, draw=bpGray, text=bpGray},
  bp/flow/.style   ={-{Latex[length=1.6mm]}, line width=0.6pt, black!75},
  bp/note/.style   ={font=\sffamily\tiny, text=bpGray, align=center},
  bp/panel/.style  ={font=\sffamily\footnotesize\bfseries, anchor=west},
  bp/frame/.style  ={draw=black!70, fill=white, line width=0.4pt},
}

%% file: fig/teaser.tex
\begin{strip}
\vspace{-30pt}
\centering
\includegraphics[width=\linewidth]{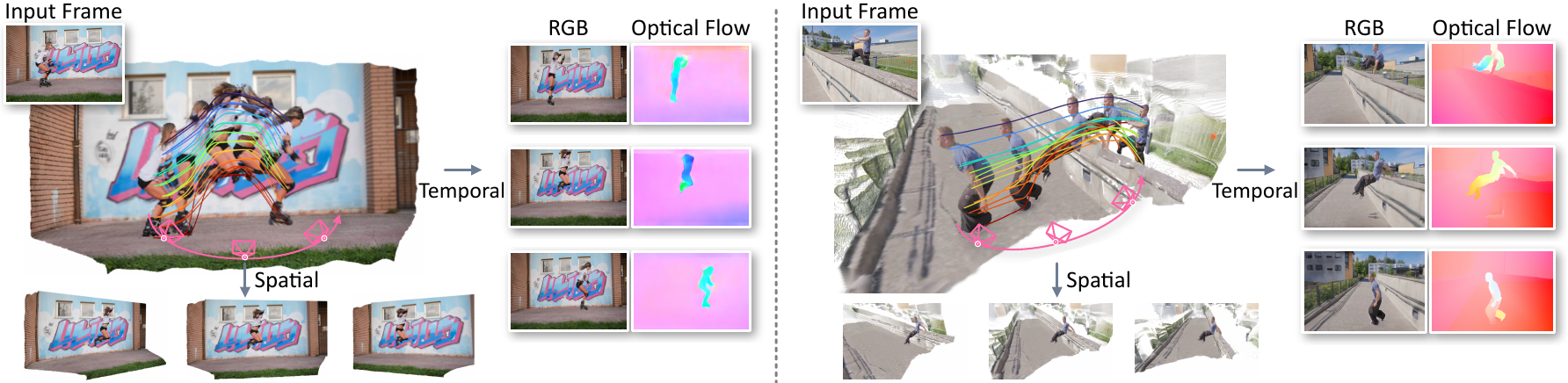}
\captionsetup{hypcap=false}
\captionof{figure}{\textbf{PixWorld4D unifies video generation and 4D reconstruction through Gaussian transport.}
Given sparse monocular observations, PixWorld4D reconstructs dynamic scenes and generates frames at unobserved times.
In each example, colored trajectories trace scene motion, and the generated frames on the right show how the scene evolves over time.
Below, we render the scene at a fixed time from successive viewpoints around it, creating a bullet-time effect.}
\captionsetup{hypcap=true}
\label{fig:\currfilebase}%
\end{strip}

%% file: sec/0_abstract.tex
\begin{abstract}
Video generation and 4D Gaussian reconstruction provide complementary capabilities for modeling dynamic worlds: the former offers strong temporal priors but lacks explicit geometry and cross-view consistency, while the latter recovers a structured, renderable scene but struggles to infer continuous motion at unobserved times from sparse observations.
We present \textbf{PixWorld4D}, a unified framework that combines video generation and 4D reconstruction.
Given sparse observations from a monocular video, a shared video backbone jointly predicts RGB frames and optical flow, while a Gaussian head predicts depth and per-pixel 3D Gaussians.
To establish consistent correspondences between generated pixels and a time-varying 3D scene representation, we propose Gaussian transport, which combines pixel correspondences from the generated flow with reconstructed depth to propagate Gaussians from observed times to target times. 
This transport converts generated pixel motion into explicit scene dynamics.
The generated RGB frames and optical flow thus provide continuous dynamic observations for the Gaussian scene, while renderings of the transported Gaussians constrain video denoising with geometric structure and appearance details.
This bidirectional interaction allows PixWorld4D to recover a dynamic 4D scene from sparse observations and render it at unobserved times and from novel viewpoints.
Experiments on novel-view synthesis, tracking, and video generation demonstrate the mutual benefits of coupling generation and reconstruction.
Project page: \href{https://jamchaos.github.io/PixWorld4D/}{PixWorld4D}.
\end{abstract}

%% file: sec/1_intro.tex
\section{Introduction}
\label{sec:intro}

Recent video generation and interactive world models~\cite{bruce2024geniegenerativeinteractiveenvironments,hadsell2026genie4,wan2025wanopenadvancedlargescale,minimax2026h3,gao2025seedance10exploringboundaries,bytedance2026seedance25} synthesize dynamic visual content and simulate evolving environments.
In parallel, advances in 4D reconstruction~\cite{Wang_2025_ICCV,xu20254dgtlearning4dgaussian,lin2026moviesmotionaware4ddynamic,kim2026learningglobalmotioncompact,NEURIPS2024_5a461bdf,Lei_2025_CVPR,zhang2026aeonunifyingvideo3d} recover explicit scene geometry and motion from videos.
These two lines of research describe the same evolving world from complementary perspectives.
Given sparse observations, generative priors can supply plausible content at unobserved times and viewpoints, while reconstructed geometry and motion can provide structural constraints for video generation.
This complementarity motivates bringing the two tasks into a unified model.

Existing approaches commonly connect generation and reconstruction through staged pipelines.
(1) \textbf{\textit{Generate then reconstruct.}} These methods~\cite{Li_2026,xie2025sv4ddynamic3dcontent,wu2024cat4dcreate4dmultiview} first generate additional temporal or multiview observations and then reconstruct a dynamic scene from them.
(2) \textbf{\textit{Reconstruct then generate.}} These methods~\cite{yu2024viewcraftertamingvideodiffusion,Ren_2025_CVPR,Yu_2025_ICCV,yang2026neoverseenhancing4dworld,kim2026learningglobalmotioncompact,Wu_2025_CVPR} first reconstruct scene geometry and use its renderings to guide video generation or enhance novel views; generated content can also be distilled back into a dynamic Gaussian representation~\cite{zhu2026worldmotiongenerativedynamic}.
Beyond staged pipelines, recent methods connect generation and reconstruction through latent-space alignment for static 3D scene generation~\cite{huang2026gen3r3dscenegeneration,go2026textto3dstitchingmultiviewreconstruction}, or jointly generate RGB and per-frame geometric representations for dynamic scenes~\cite{mi2025one4dunified4dgeneration,chen20254dnexfeedforward4dgenerative}. These advances promote the unification of video generation and reconstruction. However, how to jointly reconstruct an explicit 4D motion representation during generation and use its renderings to guide the denoising process remains an open question.

Unifying video generation and 4D reconstruction poses two challenges.
The first is the mismatch between the spaces in which denoising and rendering operate.
Latent video diffusion models such as Wan~\cite{wan2025wanopenadvancedlargescale} perform denoising in a compressed representation learned by a VAE, whereas a reconstructed Gaussian scene renders directly to pixels.  
To bridge this mismatch, existing approaches encode either Gaussian representations themselves using specialized VAEs~\cite{roessle2024l3dg,lin2025diffsplat} or their renderings using video VAEs~\cite{yang2026neoverseenhancing4dworld}.
However, these approaches rely on explicit representation conversions to connect generation and reconstruction, leaving the two tasks without a shared space for direct interaction.
The second challenge is aligning reconstructed motion with the motion synthesized by the video model.
If the reconstructed scene follows a different motion, its renderings can guide denoising toward a different scene configuration at the same target time.

To address these challenges, we present \textbf{PixWorld4D}, a model that natively unifies video generation and 4D reconstruction in a shared pixel space. Pixel-space generation provides a common interface for the two tasks.
Denoising directly in pixel space~\cite{li2026basicsletdenoisinggenerative,gao2026pixworldunifying3dscene} allows scene renderings to guide video generation without intermediate representation conversions.
Beyond appearance, we argue that optical flow makes the pixel motion underlying video generation explicit. 
The resulting pixel correspondences can guide the reconstructed scene to evolve in step with the generated video.

Specifically, given sparse frames from a monocular video, PixWorld4D uses shared features from a unified video backbone~\cite{wan2025wanopenadvancedlargescale} to generate RGB frames and dense optical flow and to decode per-pixel depth and 3D Gaussians~\cite{kerbl20233dgaussiansplattingrealtime}.
To align the reconstructed scene with the synthesized motion, we introduce \emph{Gaussian transport}, which combines the pixel correspondences from optical flow with reconstructed depth to recover scene flow and move Gaussians to the target time for rendering.
During training, diffusion supervision on these renderings directly optimizes the dynamic scene through differentiable rendering.
At inference, the renderings are fed back into the video generation ODE to guide denoising.

In summary, our main contributions include:
\begin{itemize}
    \item We natively unify video generation and 4D reconstruction within a single model operating in a shared pixel space, enabling direct interaction between generative denoising and scene rendering.
    \item We introduce Gaussian transport to align the motion of the reconstructed scene with the generated video. Optical flow generated jointly with RGB frames makes the synthesized motion explicit, and we combine its pixel correspondences with reconstructed depth to move 3D Gaussians to the target time.
    \item Extensive experiments validate the effectiveness of PixWorld4D across multiple tasks and demonstrate the mutual benefits of video generation and 4D reconstruction.
\end{itemize}

%% file: fig/method_overview.tex
\begin{figure*}[t]
\centering
\includegraphics[width=0.98\linewidth]{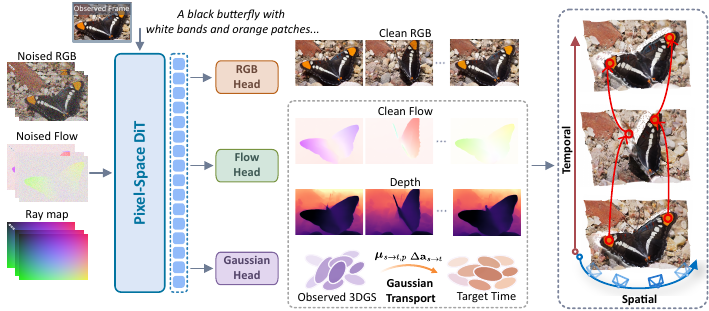}
\caption{\textbf{Overview of PixWorld4D.}
The shared DiT backbone feeds RGB, flow, and Gaussian heads that predict clean RGB frames, optical flow, depth, and 3D Gaussians.
Gaussian transport uses optical flow and depth to move Gaussians from observed frames to the target time and updates their attributes.
The resulting scene can be rendered at different times and viewpoints, with red trajectories tracing motion over time and blue camera icons indicating novel viewpoints.}
\label{fig:method_overview}
\end{figure*}

%% file: sec/2_related_work.tex
\section{Related Work}
\label{sec:related_work}

\noindent \textbf{Dynamic Reconstruction and Motion Modeling}.
Per-scene optimization methods~\cite{Yang_2024_CVPR,Wu_2024_CVPR,luiten2023dynamic3dgaussianstracking,wang2025freetimegsfreegaussianprimitives,li2021neuralsceneflowfields,Wang_2025_ICCV,Lei_2025_CVPR,fang2026chat} reconstruct dynamic representations by fitting time-varying geometry, appearance, and motion to the observations of each scene.
Geometric foundation models~\cite{wang2024dust3r,wang2025vggt,wang2025cut3r,keetha2026mapanythinguniversalfeedforwardmetric,wang2026pi3permutationequivariantvisualgeometry} have enabled generalizable image-to-3D prediction.
Feed-forward 3D Gaussian reconstruction methods~\cite{chen2024mvsplatefficient3dgaussian,an2026c3glearningcompact3d,ye2024poseproblemsurprisinglysimple,jiang2025anysplatfeedforward3dgaussian} directly predict renderable scenes from sparse images.
Subsequent work~\cite{ren2024l4gmlarge4dgaussian,ma20254dlrmlargespacetimereconstruction,liang2025feedforwardbullettimereconstructiondynamic,lin2025dgslrmrealtimedeformable3d,hur2026ufo4dunposedfeedforward4d,wu2026streamsplatonlinedynamic3d,xu20254dgtlearning4dgaussian} extends this approach to dynamic scenes by predicting time-varying Gaussian representations.
MoVieS~\cite{lin2026moviesmotionaware4ddynamic} and C4G~\cite{kim2026learningglobalmotioncompact} condition on a target timestamp to predict the 3D Gaussian scene at that time.
For street scenes, methods~\cite{yang2024stormspatiotemporalreconstructionmodel,chen2025dggtfeedforward4dreconstruction,yu2026streetforwardperceivingdynamicstreet} learn per-pixel velocities or displacements to interpolate Gaussian motion.
However, reconstructing motion between sparse observations remains ambiguous.
Video generative models offer complementary motion priors learned from large-scale video data, which can help infer how visual content evolves between observed frames.
We incorporate these priors through jointly generated optical flow, combining its pixel correspondences with reconstructed depth to guide Gaussian transport.

\vspace{1mm}
\noindent \textbf{Synergistic Modeling of Reconstruction and Video Generation}.
Existing approaches connect video generation and scene reconstruction through two main strategies.
(1) Generate then reconstruct. These methods~\cite{xie2025sv4ddynamic3dcontent,wu2024cat4dcreate4dmultiview,Li_2026} synthesize additional temporal or multiview observations and fit a dynamic scene representation to them.
(2) Reconstruct then generate. These methods~\cite{yu2024viewcraftertamingvideodiffusion,Ren_2025_CVPR,Yu_2025_ICCV,yang2026neoverseenhancing4dworld,kim2026learningglobalmotioncompact,chen2025dggtfeedforward4dreconstruction,Wu_2025_CVPR,lan2026holo4dholistic4dreconstruction,mao2026manifold4ddenoisingpointcloud} use reconstructed geometry or rendered novel views to guide image or video generation.
Some methods~\cite{zhu2026worldmotiongenerativedynamic,Wu_2025_CVPR} further distill generated or enhanced views back into the scene representation to refine reconstruction.
Beyond staged pipelines, recent methods more closely integrate generation and reconstruction by jointly predicting visual content and geometry~\cite{chen20254dnexfeedforward4dgenerative,mi2025one4dunified4dgeneration,gao2026pixworldunifying3dscene} or by connecting models through feature alignment and latent-space adaptation~\cite{huang2026gen3r3dscenegeneration,go2026textto3dstitchingmultiviewreconstruction,zhang2026latentbridgevideolatents,liu2026pixelsvideopriors4d,wu2026geometryforcingmarryingvideo,zhang2026aeonunifyingvideo3d}.
These efforts span static 3D scenes~\cite{bahmani2025lyragenerative3dscene} and dynamic representations such as per-frame pointmaps~\cite{chen20254dnexfeedforward4dgenerative,mi2025one4dunified4dgeneration} and deformable Gaussians~\cite{pan2026diff4splatcontrollable4dscene}.
However, joint prediction or feature alignment alone does not ensure that reconstructed motion follows the generated video.
PixWorld4D aligns this motion through Gaussian transport driven by jointly generated optical flow and reconstructed depth.
The resulting renderings receive diffusion supervision during training and guide video denoising at inference.

%% file: sec/3_method.tex
\section{Method}
\label{sec:method}

Following previous studies~\cite{xu20254dgtlearning4dgaussian,lin2026moviesmotionaware4ddynamic,yang2026neoverseenhancing4dworld,zhang2026aeonunifyingvideo3d} on monocular 4D reconstruction, we consider a posed monocular video $\mathcal V=\{\mathbf{I}_i,\mathbf{P}_i,\mathbf{K}_i,\mathbf{F}_i\}_{i=1}^{N}$, where $\mathbf{I}_i\in\mathbb R^{3\times H\times W}$, $\mathbf{P}_i\in SE(3)$, $\mathbf{K}_i\in\mathbb R^{3\times3}$, and $\mathbf{F}_i\in\mathbb R^{2\times H\times W}$ denote the RGB frame, camera pose, intrinsics, and forward optical flow in pixel units, respectively.
Let $\mathcal C\subseteq\{1,\ldots,N\}$ denote the observed frame indices.
Given the sparse observations $\{\mathbf{I}_i\}_{i\in\mathcal C}$ and camera parameters for all frames, we aim to generate the unobserved video frames and optical flow while jointly modeling the scene's appearance, geometry, and motion.
Optical flow provides supervision during training and is predicted at inference.

\subsection{Pixel-Space Generation and Reconstruction}
\label{sec:method_shared}

\vspace{1mm} \noindent \textbf{Pixel-space diffusion.}
Pixel-space diffusion defines the noisy state directly in RGB space, without VAE encoding.
Let $\mathbf{x}\in\mathbb R^{3\times H\times W}$ be a clean RGB image, $c$ the conditioning information, and $\boldsymbol{\epsilon}\sim\mathcal N(0,\mathbf I)$ Gaussian noise.
We use the linear interpolation path~\cite{liu2022flow} and predict the clean data:
\begin{equation}
\mathbf{x}_\sigma=(1-\sigma)\mathbf{x}+\sigma\boldsymbol{\epsilon},\quad
\widehat{\mathbf{x}}=f_{\boldsymbol{\theta}}(\mathbf{x}_\sigma,\sigma,c),
\label{eq:pixel_noising}
\end{equation}
where $\sigma\in[0,1]$, with zero denoting clean data and one pure noise.
Following the clean-image parameterization studied in JiT~\cite{li2026basicsletdenoisinggenerative}, the network output can be converted into a velocity for the generative process.
For $\sigma>0$, the target and predicted velocities are
\begin{equation}
\mathbf{v}=\boldsymbol{\epsilon}-\mathbf{x},\qquad \widehat{\mathbf{v}}=\frac{\mathbf{x}_\sigma-\widehat{\mathbf{x}}}{\sigma}.
\end{equation}
The standard flow-matching objective is therefore
\begin{equation}
\mathcal L_{\mathrm{FM}}
=\mathbb E\!\left[\|\widehat{\mathbf{v}}-\mathbf{v}\|_2^2\right]
=\mathbb E\!\left[\frac{\|\widehat{\mathbf{x}}-\mathbf{x}\|_2^2}{\sigma^2}\right].
\label{eq:pixel_fm}
\end{equation}
The expectations are over $\mathbf{x}$, $\boldsymbol{\epsilon}$, and $\sigma$.
This clean-image parameterization provides a common pixel-space interface for video generation and rendering, allowing rendered observations to receive supervision directly in RGB space.

\vspace{1mm} \noindent \textbf{Joint RGB and optical-flow generation.}
As shown in \cref{fig:method_overview}, we jointly generate RGB frames and adjacent forward optical flow using a shared video backbone~\cite{wan2025wanopenadvancedlargescale} to explicitly represent the pixel-level motion underlying the generated video.
Prior methods~\cite{pmlr-v267-chefer25a,chen2026flowwamopticalflowunified} have explored joint video and optical-flow generation in latent space, encoding flow with a VAE and generating the resulting latents jointly with video latents.
We instead generate optical flow directly in pixel space.
Optical flow is normalized as $\bar{\mathbf{F}}_i=\mathbf{F}_i/\sqrt{H^2+W^2}$.
During training, we apply the noising process in~\cref{eq:pixel_noising} to RGB frames and normalized optical flow using independent Gaussian noise for each modality.
Observed RGB frames remain clean, whereas all adjacent optical flow fields are generated, including those originating at observed frames.

Specifically, we adapt a Wan backbone~\cite{wan2025wanopenadvancedlargescale} to process pixel-space inputs without VAE encoding.
The input concatenates noisy RGB, normalized noisy flow, camera ray maps~\cite{sitzmann2021lfns}, observed RGB values, and an observation mask.
The Transformer produces shared spatiotemporal features conditioned on a video-level text description $y$ and noise level $\sigma$.
The backbone uses spatiotemporal RoPE~\cite{su2023roformerenhancedtransformerrotary}, with temporal positions determined by frame indices $i$.
We adopt pixel-space heads based on the lightweight convolutional design of DiP~\cite{chen2026diptamingdiffusionmodels}.
Separate RGB and optical-flow heads combine their respective noisy inputs with shared DiT features to predict clean RGB frames $\widehat{\mathbf{I}}_i$ and normalized optical flow $\widehat{\bar{\mathbf{F}}}_i$.
Since optical flow describes pixel displacements between frames, we further augment the optical-flow head with spatiotemporal attention to aggregate cross-frame motion cues and spatial context.

\vspace{1mm} \noindent \textbf{Pixel-aligned Gaussian reconstruction.}
Following the lightweight convolutional design of DiP~\cite{chen2026diptamingdiffusionmodels}, our Gaussian head 
uses shared features from the same generation backbone to
predict per-pixel depth $\widehat D_{i,p}$, which is unprojected to recover Gaussian centers, along with other Gaussian attributes~\cite{kerbl20233dgaussiansplattingrealtime}.
The resulting Gaussian is parameterized as
\begin{equation}
\mathbf{g}_{i,p}=(\boldsymbol\mu_{i,p},\mathbf{a}_{i,p}),
\end{equation}
where $i$ and $p$ index frames and pixels, respectively, and $\boldsymbol\mu_{i,p}\in\mathbb R^3$ denotes the Gaussian center.
 $\mathbf{a}_{i,p}\in\mathbb R^{35}$ comprises opacity $\alpha_{i,p}\in[0,1]$, scales $\mathbf{s}_{i,p}\in\mathbb R^{3}$, a unit rotation quaternion $\mathbf{q}_{i,p}\in\mathbb R^{4}$, and spherical-harmonic color coefficients $\mathbf{c}_{i,p}\in\mathbb R^{27}$.
We combine the optical flow generated above with the depth predicted during Gaussian reconstruction to recover scene flow, which guides Gaussian transport for rendering at target times.

\subsection{Flow-Guided Gaussian Transport}
\label{sec:method_transport}

Given the source frame $s$ and the target frame $t$, Gaussian transport updates both the centers and attributes of the source Gaussians for target-time rendering.

\vspace{1mm} \noindent \textbf{Correspondence-guided updates.}
Point trackers~\cite{harley2022particle,Doersch_2023_ICCV,karaev2024cotracker} iteratively refine initialized point trajectories using local feature correlations.
Inspired by this approach, we use generated optical flow as an initial correspondence and learn a residual correction before Gaussian transport.
The optical-flow head incorporates spatial and temporal context through spatiotemporal attention, providing cross-frame motion cues for correspondence refinement.
We therefore sample its intermediate features at corresponding source and target pixels to predict residual updates to optical flow.
Let $\mathbf{h}_k$ denote its intermediate feature map at frame $k$.
Let $\widehat{\mathbf F}_k$ denote the denormalized generated forward optical flow from frame $k$ to $k+1$. For a source pixel $\mathbf p\in\mathbb R^2$ in frame $k$, this flow gives an initial target location $\mathbf q=\mathbf p+\widehat{\mathbf F}_k(\mathbf p)$ in frame $k+1$.
We bilinearly sample target features on a $5\times5$ neighborhood centered at $\mathbf q$ and compute their cosine similarities with the source feature $\mathbf h_k(\mathbf p)$.
A lightweight correction head takes the local matching scores, the source feature $\mathbf h_k(\mathbf p)$, the sampled target feature $\mathbf h_{k+1}(\mathbf q)$, and their difference $\mathbf h_{k+1}(\mathbf q)-\mathbf h_k(\mathbf p)$ as input to predict a two-dimensional residual $\Delta\mathbf F_k(\mathbf p)\in\mathbb R^2$:
\begin{equation}
\mathbf F_k^{\mathrm{ref}}(\mathbf p)=\widehat{\mathbf F}_k(\mathbf p)+\Delta\mathbf F_k(\mathbf p).
\label{eq:flow_refinement}
\end{equation}
The refined flow determines the correspondences used for both position transport and attribute updates.

Moving Gaussian centers alone cannot accommodate changes in local shape and appearance.
The refined correspondences allow us to sample more accurately aligned source and target features for Gaussian attribute updates.
For each source-to-target correspondence established by the refined flow, we sample the source and target features at the corresponding pixels and concatenate them with their difference:
\begin{equation}
\mathbf{z}_{s,t,p}=\left[\mathbf{h}_s(\mathbf{p}_s),\mathbf{h}_t(\mathbf{p}_t),\mathbf{h}_t(\mathbf{p}_t)-\mathbf{h}_s(\mathbf{p}_s)\right].
\end{equation}
A convolutional attribute predictor takes $\mathbf z_{s,t,p}$ and estimates a residual $\Delta\mathbf{a}_{s\rightarrow t,p}$ to update the Gaussian attributes:
\begin{equation}
\mathbf{a}_{s\rightarrow t,p}=\mathbf{a}_{s,p}+\Delta\mathbf{a}_{s\rightarrow t,p}.
\label{eq:attribute_update}
\end{equation}

\vspace{1mm} \noindent \textbf{Lifting pixel correspondences to scene motion.}
For a source frame $s$ and a later target frame $t$, we start from the source Gaussian's pixel coordinates $\mathbf{p}_s$ and compose refined optical flow along the trajectory:
\begin{equation}
\mathbf{p}_{k+1}=\mathbf{p}_k+\mathbf{F}^{\mathrm{ref}}_k(\mathbf{p}_k),\quad k=s,\ldots,t-1.
\label{eq:flow_composition}
\end{equation}
We sample flow bilinearly at noninteger positions.
Given the resulting target pixel $\mathbf{p}_t=\Phi_{s\rightarrow t}(\mathbf{p}_s)$, we use the predicted depth and target camera parameters to recover the transported Gaussian center:
\begin{equation}
\boldsymbol\mu_{s\rightarrow t,p}
=\Pi_t^{-1}\!\left(\mathbf{p}_t,\widehat D_{t,\mathbf{p}_t}\right),
\label{eq:transport_position}
\end{equation}
where $\Pi_t^{-1}$ unprojects the target pixel into world coordinates using the target camera pose $\mathbf{P}_t$ and intrinsics $\mathbf{K}_t$.

Forward transport may leave gaps in regions occluded in the earlier observation.
To improve coverage, we transport Gaussians from the nearest observed frames before and after $t$:
\begin{equation}
s^-=\max\{s\!\in\!\mathcal C:s\!<\!t\},\,
s^+=\min\{s\!\in\!\mathcal C:s\!>\!t\}.
\end{equation}
We use composed forward flow for the earlier frame and inverse correspondences for the later frame.
Let $\mathcal G_s$ denote the Gaussian scene predicted for frame $s$.
We update the centers and attributes of both sets of Gaussians, then merge and render them at the target time:
\begin{equation}
\widetilde{\mathcal G}_t=\bigcup_{s\in\{s^-,s^+\}}\mathcal T_{\boldsymbol{\phi}}(\mathcal G_s,s,t),\quad
\widetilde{\mathbf{I}}_t=\mathcal R(\widetilde{\mathcal G}_t,\mathbf{P}_t,\mathbf{K}_t),
\label{eq:transport_render}
\end{equation}
where $\mathcal T_{\boldsymbol{\phi}}$ updates Gaussian positions and attributes, and $\mathcal R$ denotes differentiable Gaussian rendering.
The resulting image can receive diffusion supervision directly in RGB pixel space.

\subsection{Training and Inference}
\label{sec:method_training}

\vspace{1mm} \noindent \textbf{RGB and optical-flow supervision.}
We supervise RGB and optical-flow generation with flow-matching objectives, and additionally apply an LPIPS perceptual loss to RGB predictions:
\begin{equation}
\mathcal L_{\mathrm{gen}}=\mathcal L_{\mathrm{FM}}^{\mathrm{rgb}}
+\lambda_{\mathrm{rgb}}\mathcal L_{\mathrm{LPIPS}}^{\mathrm{rgb}}
+\lambda_{\mathrm{flow}}\mathcal L_{\mathrm{FM}}^{\mathrm{flow}}.
\end{equation}
Although optical flow is generated in a normalized representation, its prediction errors are computed after denormalization to pixel units, avoiding the small loss magnitudes induced by image-diagonal normalization.

\vspace{1mm} \noindent \textbf{Gaussian supervision.}
We supervise Gaussian renderings with flow matching and LPIPS, and constrain the reconstructed geometry with a depth loss:
\begin{equation}
\mathcal L_{\mathrm{gs}}=\mathcal L_{\mathrm{FM}}^{\mathrm{render}}
+\lambda_{\mathrm{gs}}\mathcal L_{\mathrm{LPIPS}}^{\mathrm{render}}
+\lambda_{\mathrm d}\mathcal L_{\mathrm{depth}}.
\end{equation}
The depth term uses a smooth-$L_1$ loss in log space.

\vspace{1mm} \noindent \textbf{Scene-flow regularization.}
We additionally regularize the 3D motion jointly induced by the predicted optical flow and depth.
For each valid pixel correspondence between adjacent frames, we unproject both endpoints using their predicted depths and camera parameters.
Their difference gives the predicted scene flow.
We use an $L_1$ loss $\mathcal L_{\mathrm{sf}}$ to measure its discrepancy from the scene flow derived from ground-truth optical flow and depth.

The overall training objective is
\begin{equation}
\mathcal L=\mathcal L_{\mathrm{gen}}+\mathcal L_{\mathrm{gs}}+\lambda_{\mathrm{sf}}\mathcal L_{\mathrm{sf}}.
\label{eq:training_loss}
\end{equation}
We set $\lambda_{\mathrm{rgb}}=\lambda_{\mathrm{gs}}=\lambda_{\mathrm d}=0.1$ and $\lambda_{\mathrm{flow}}=\lambda_{\mathrm{sf}}=0.01$.

\vspace{1mm} \noindent \textbf{Rendering-guided inference.}
We jointly denoise RGB and optical flow.
Let $\sigma'$ denote the switching threshold.
At noise levels $\sigma\geq\sigma'$, the RGB branch supplies the clean-image estimate.
When $\sigma<\sigma'$, we instead use the transported Gaussian rendering $\widetilde{\mathbf I}_t^\sigma$ as the clean-image estimate for each unobserved frame.
Generated intermediate frames can be overly smooth, losing fine texture details.
Similar detail loss has been reported in video synthesis~\cite{ren2025turbo2k}.
By transporting texture-bearing Gaussians according to the generated motion, these renderings help preserve fine details and maintain their temporal consistency during denoising.
An Euler ODE step to $\sigma_{\mathrm{next}}<\sigma$ then updates the RGB state as
\begin{equation}
\mathbf I_{t,\sigma_{\mathrm{next}}}=\frac{\sigma_{\mathrm{next}}}{\sigma}\mathbf I_{t,\sigma}
+\left(1-\frac{\sigma_{\mathrm{next}}}{\sigma}\right)\widetilde{\mathbf I}_t^\sigma.
\label{eq:joint_euler}
\end{equation}
Optical flow continues to use its own clean prediction for the ODE update.
The updated RGB state enters the next denoising step, allowing the reconstructed dynamic scene to guide video generation.

%% file: sec/4_experiments.tex
\section{Experiments}
\label{sec:exp}

\begin{table*}[t]
  \input{tables/novel_view_synthesis}
\end{table*}

\begin{table}[t]
  \input{tables/dycheck_cross_camera}
\end{table}
\input{fig/qualitative_nvs}

\subsection{Settings}
\label{sec:training_details}
\noindent \textbf{Training Details}.
We trained on DynamicReplica~\cite{karaev2023dynamicstereo}, TartanAir V1~\cite{tartanair2020iros}, Spring~\cite{mehl2023spring}, Sintel~\cite{Butler:ECCV:2012}, MOVi-F~\cite{greff2022kubric}, and Virtual KITTI 2~\cite{cabon2020vkitti2,gaidon2016virtual}.
Ideal training data for joint video and optical-flow generation would pair short video clips with adjacent-frame optical flow and text accurately describing the motion within each clip.
However, existing optical-flow datasets often contain sequences spanning hundreds of frames, making it difficult to provide accurate motion descriptions for arbitrary sampled windows.
We therefore follow the sparse-observation setting of 4D reconstruction, using observed frames within each window to constrain motion.
We generate captions that describe the scene's overall appearance and environment rather than specific actions.
During training, we randomly sample clips of 21 consecutive frames along a single camera trajectory within each scene.
Within each clip, we select observed frames at a stride of five.
We use a video backbone based on Wan2.2~\cite{wan2025wanopenadvancedlargescale} and train at a resolution of $320\times480$ on 32 NVIDIA H20 GPUs for approximately 3--4 days.
Further training details are provided in the supplementary material.

\vspace{1mm} \noindent \textbf{Evaluation.}
We evaluate PixWorld4D on novel view synthesis, point tracking, and video generation quality.
For dynamic novel view synthesis, we use DyCheck~\cite{gao2022dycheck}, TUM-Dynamics~\cite{sturm2012rgbdslam}, and NVIDIA Dynamic Scenes~\cite{yoon2020dynamicviewsynthesis}, and report PSNR, SSIM~\cite{wang2004ssim}, and LPIPS~\cite{zhang2018lpips}.
For methods that do not require input camera poses, we refine camera poses after reconstruction to enable a fair comparison.
We evaluate point tracking on the Aria Digital Twin validation split of TAPVid-3D~\cite{koppula2024tapvid3d}.
For video generation, we use VBench~\cite{Huang_2024_CVPR} to assess video quality. We also estimate camera trajectories from the generated frames with the geometry foundation model $\pi^3$~\cite{wang2026pi3permutationequivariantvisualgeometry} and report ATE and RPE~\cite{sturm2012rgbdslam} as measures of cross-view geometric consistency.

\subsection{Novel View Synthesis}
\label{sec:novel_view_synthesis}
On DyCheck, we follow the strided sampling strategy of C4G~\cite{kim2026learningglobalmotioncompact} and use the 32 even-indexed frames from 0 through 62 as input.
We evaluate renderings at odd-indexed timestamps from the input camera (\cref{tab:novel_view_synthesis}).
For cross-camera evaluation, we render the Gaussians reconstructed from the input camera's observations from the viewpoint of a second camera (\cref{tab:dycheck_cross_camera}).
We compute cross-camera metrics only over co-visible regions.
On TUM-Dynamics, we use frames $0,6,\ldots,90$ as input and evaluate at the intervening midpoints $3,9,\ldots,87$.
On NVIDIA Dynamic, we use the first 30 frames, cycling through the cameras and taking one image at each timestamp from the corresponding camera.
We use the even-indexed frames as input and evaluate renderings at odd-indexed timestamps.

\Cref{tab:novel_view_synthesis,fig:qualitative_nvs} compare direct reconstructions with their generatively enhanced outputs.
Conditioning on reconstructed views allows NeoVerse~\cite{yang2026neoverseenhancing4dworld} and C4G~\cite{kim2026learningglobalmotioncompact} to repair rendering artifacts, but the enhancement can also alter correctly rendered content.
On DyCheck and TUM-Dynamics, all three metrics worsen after enhancement for both methods.
In our unified framework, we combine optical flow that captures the plausible motion synthesized by the video model with reconstructed depth to transport Gaussians from observed frames to the target time.
We then feed the resulting renderings back into the denoising process.
This lets observed textures move with the scene and provides geometric and appearance constraints that help keep the generated frames consistent.

\subsection{Motion Evaluation}
\label{sec:motion_evaluation}
We evaluate motion on the official Aria Digital Twin (ADT) validation split of TAPVid-3D~\cite{koppula2024tapvid3d}.
PixWorld4D is trained on large-scale optical flow datasets~\cite{greff2022kubric,cabon2020vkitti2,gaidon2016virtual} and tracks pixels across frames by composing the predicted flow fields.
As shown in \cref{tab:motion_evaluation}, PixWorld4D achieves lower 2D EPE than all baselines.
Its 3D EPE is close to that of other methods.
\begin{table}[!t]
  \input{tables/motion_evaluation}
\end{table}
\input{tables/vbench}
Other methods~\cite{lin2026moviesmotionaware4ddynamic,yang2026neoverseenhancing4dworld,kim2026learningglobalmotioncompact} leverage geometric priors from the pretrained VGGT model~\cite{wang2025vggt} for 3D tracking.
VGGT is trained on a large collection of datasets with 3D annotations and uses cross-view point correspondences derived from 3D geometry as tracking supervision.
However, we still outperform 4DGT~\cite{xu20254dgtlearning4dgaussian} and C4G~\cite{kim2026learningglobalmotioncompact} in terms of 3D EPE.
We use pixel correspondences linking reconstructed scene motion to the motion synthesized by the video model to unify video generation and 4D reconstruction.

\input{tables/reconstruction_feedback_ablation}

\subsection{Video Quality}
\label{sec:video_quality}
We evaluate on 10 randomly sampled scenes from the official MOVi-F validation split~\cite{greff2022kubric}.
All methods use the same image--text prompts and camera trajectories to generate evaluation videos.
We assess video quality using VBench~\cite{Huang_2024_CVPR}, including subject consistency, background consistency, temporal flickering, and motion smoothness.
As shown in \cref{tab:vbench}, PixWorld4D outperforms all baselines on the four VBench metrics.
Methods that enhance rendered videos after 4D reconstruction can struggle to maintain temporal coherence and content consistency.
PixWorld4D uses generated optical flow to drive 4D Gaussian motion and feeds the resulting renderings back into the video denoising process, promoting temporal consistency.

\begin{figure}[!t]
  \centering
  \includegraphics[width=\columnwidth]{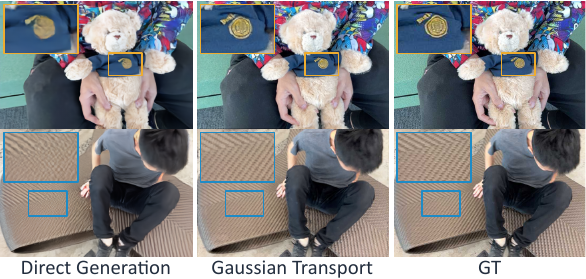}
  \caption{\textbf{Comparison of results from Gaussian transport and direct generation.}}
  \label{fig:generation_transport}
\end{figure}
We further evaluate cross-view geometric consistency by using $\pi^3$~\cite{wang2026pi3permutationequivariantvisualgeometry} to estimate camera poses from the generated images and comparing them with the target camera poses.
We report absolute trajectory error (ATE) and the translational (RPE-t) and rotational (RPE-r) components of relative pose error~\cite{sturm2012rgbdslam}.
PixWorld4D achieves lower relative pose errors than the generative-enhancement baselines, indicating better consistency with the target camera motion.

\subsection{Ablations}
\vspace{1mm} \noindent \textbf{Flow refinement and scene-flow regularization.}
\Cref{tab:motion_evaluation} evaluates both components for motion estimation.
Removing flow refinement degrades all tracking metrics, showing that correspondence-guided residual updates improve pixel correspondences and the resulting 3D motion.
Removing scene-flow regularization substantially increases 3D EPE, with only minor changes in the 2D tracking metrics.
These results show that our regularization improves the accuracy of scene flow estimation.

\vspace{1mm} \noindent \textbf{Gaussian attribute residuals.}
Attribute updates improve reconstruction PSNR and SSIM on all three datasets and reduce LPIPS on DyCheck and TUM-Dynamics (\cref{tab:reconstruction_feedback_ablation}).
These results show that moving Gaussian centers alone is insufficient; residual attribute updates help accommodate changes in local geometry and appearance, improving the transported renderings.

\vspace{1mm} \noindent \textbf{Complementarity of generation and reconstruction.}
As shown in \cref{tab:reconstruction_feedback_ablation}, direct RGB predictions achieve higher PSNR and Gaussian renderings achieve lower LPIPS across all three datasets.
The generative branch predicts the overall image, and Gaussian transport preserves appearance details from the observed frames, as illustrated by the woven texture in~\cref{fig:generation_transport}.
Feeding the Gaussian renderings back into denoising lets the generative branch use these details and improves PSNR, SSIM, and LPIPS on all three datasets.
As shown in \cref{tab:vbench}, reconstruction feedback also improves subject consistency and reduces camera pose errors, indicating that the generated videos better follow the target camera trajectories.

%% file: tables/novel_view_synthesis.tex
\begingroup
\centering
\caption{\textbf{Novel view synthesis on dynamic scenes.} Methods are grouped into feed-forward reconstruction and generative enhancement. Bold and underlining denote the best and second-best results in each column, respectively.}
\label{tab:novel_view_synthesis}
\small
\renewcommand{\arraystretch}{1}
\resizebox{0.9\textwidth}{!}{%
\begin{tabular}{l|ccc|ccc|ccc}
\toprule
\multicolumn{1}{c|}{\multirow{2}{*}[-2.7pt]{Method}} & \multicolumn{3}{c|}{DyCheck} & \multicolumn{3}{c|}{TUM-Dynamics} & \multicolumn{3}{c}{NVIDIA} \\
\cmidrule(lr){2-4}\cmidrule(lr){5-7}\cmidrule(lr){8-10}
& PSNR$\uparrow$ & SSIM$\uparrow$ & LPIPS$\downarrow$ & PSNR$\uparrow$ & SSIM$\uparrow$ & LPIPS$\downarrow$ & PSNR$\uparrow$ & SSIM$\uparrow$ & LPIPS$\downarrow$ \\
\midrule
\multicolumn{10}{l}{\textit{Feed-Forward 4D Reconstruction}} \\
4DGT~\cite{xu20254dgtlearning4dgaussian} & 20.87 & 0.5451 & 0.3815 & 17.99 & 0.6037 & 0.4108 & 14.83 & 0.3049 & 0.6339 \\
MoVieS~\cite{lin2026moviesmotionaware4ddynamic} & 21.91 & \underline{0.6760} & \underline{0.2292} & \underline{19.71} & \underline{0.6846} & \underline{0.2760} & 16.05 & \underline{0.3285} & 0.4760 \\
NeoVerse~\cite{yang2026neoverseenhancing4dworld} & \underline{22.12} & 0.6037 & 0.2949 & 19.15 & 0.6169 & 0.3318 & 10.83 & 0.1738 & 0.6905 \\
AEON~\cite{zhang2026aeonunifyingvideo3d} & 19.96 & 0.5529 & 0.3938 & 19.26 & 0.6494 & 0.3513 & \underline{18.56} & 0.3029 & \underline{0.4047} \\
C4G~\cite{kim2026learningglobalmotioncompact} & 21.53 & 0.5810 & 0.3400 & 19.22 & 0.5751 & 0.3321 & 14.94 & 0.3239 & 0.6509 \\
\midrule
\multicolumn{10}{l}{\textit{Generative Enhancement}} \\
NeoVerse~\cite{yang2026neoverseenhancing4dworld} & 19.23 & 0.4630 & 0.3265 & 16.64 & 0.5183 & 0.3464 & 12.87 & 0.2622 & 0.6750 \\
C4G~\cite{kim2026learningglobalmotioncompact} & 14.51 & 0.3307 & 0.4316 & 10.95 & 0.1645 & 0.5949 & 13.38 & 0.2064 & 0.6241 \\
\midrule
\textbf{Ours} & \textbf{23.84} & \textbf{0.6776} & \textbf{0.2142} & \textbf{20.68} & \textbf{0.6848} & \textbf{0.2468} & \textbf{19.46} & \textbf{0.3481} & \textbf{0.4006} \\
\bottomrule
\end{tabular}%
}
\par\endgroup

%% file: tables/dycheck_cross_camera.tex
\centering\small
\caption{\textbf{Cross-camera novel view synthesis on DyCheck.} `m' denotes metrics computed over co-visible regions only.}
\label{tab:dycheck_cross_camera}
\small
\resizebox{0.9\columnwidth}{!}{
\begin{tabular}{l|ccc}
\toprule
Method & mPSNR$\uparrow$ & mSSIM$\uparrow$ & mLPIPS$\downarrow$ \\
\midrule
4DGT~\cite{xu20254dgtlearning4dgaussian} & 11.73 & 0.3895 & 0.6432 \\
MoVieS~\cite{lin2026moviesmotionaware4ddynamic} & 11.00 & \underline{0.3902} & \textbf{0.5165} \\
NeoVerse~\cite{yang2026neoverseenhancing4dworld} & \underline{11.82} & 0.3684 & 0.5908 \\
C4G~\cite{kim2026learningglobalmotioncompact} & 10.89 & 0.3624 & 0.6332 \\
\midrule
\textbf{Ours} & \textbf{12.10} & \textbf{0.4905} & \underline{0.5278} \\
\bottomrule
\end{tabular}}

%% file: fig/qualitative_nvs.tex
\begin{figure*}[p]
\centering
\includegraphics[width=0.98\linewidth]{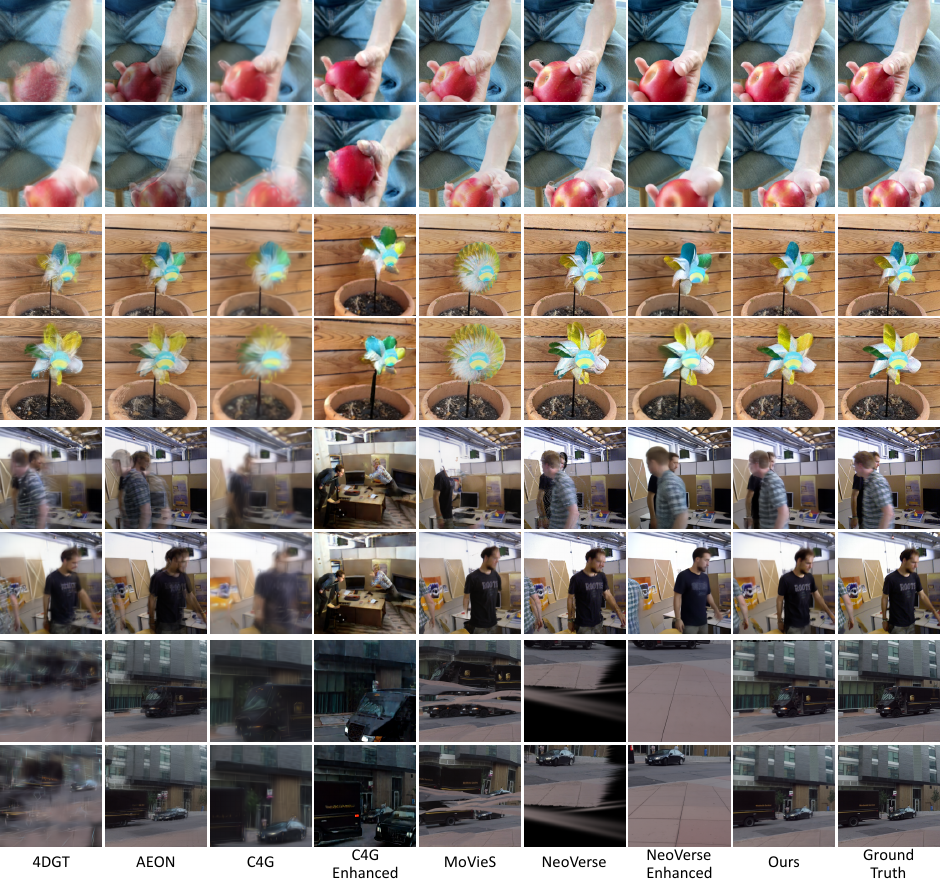}
\caption{\textbf{Qualitative comparison of novel view synthesis.}
We compare direct reconstructions, the generatively enhanced variants of C4G and NeoVerse, and PixWorld4D against the ground truth.
PixWorld4D better preserves moving objects and their appearance.}
\label{fig:qualitative_nvs}
\end{figure*}

%% file: tables/motion_evaluation.tex
\centering
\caption{\textbf{Motion estimation on the official validation split of TAPVid-3D.}}
\label{tab:motion_evaluation}
\renewcommand{\arraystretch}{1}
\resizebox{\columnwidth}{!}{
\begin{tabular}{l|cccc}
\toprule
Method & EPE$_{\mathrm{2D}}$$\downarrow$ & $\delta_{\mathrm{2D}}^{5\,\mathrm{px}}$$\uparrow$ & $\delta_{\mathrm{2D}}^{10\,\mathrm{px}}$$\uparrow$ & EPE$_{\mathrm{3D}}$$\downarrow$ \\
\midrule
4DGT~\cite{xu20254dgtlearning4dgaussian} & 18.73 & 44.54 & 64.75 & 0.7141 \\
MoVieS~\cite{lin2026moviesmotionaware4ddynamic} & 13.48 & \underline{73.40} & 78.35 & \textbf{0.3082} \\
NeoVerse~\cite{yang2026neoverseenhancing4dworld} & 14.49 & 60.34 & 70.08 & \underline{0.3157} \\
C4G~\cite{kim2026learningglobalmotioncompact} & 22.18 & 26.21 & 48.60 & 0.5775 \\
\midrule
Ours w/o UV refi. & 10.09 & 70.20 & 81.62 & 0.3874 \\
Ours w/o sf & \textbf{9.10} & 72.52 & \textbf{83.99} & 0.3776 \\
\textbf{Ours} & \underline{9.20} & \textbf{73.45} & \underline{83.36} & 0.3242 \\
\bottomrule
\end{tabular}
}

%% file: tables/vbench.tex
\begin{table*}[p]
\centering
\caption{\textbf{Video quality and camera pose accuracy for novel view generation.} The $+$ variants use generative enhancement. w/o recon. fb. means without reconstruction feedback.}
\label{tab:vbench}
\renewcommand{\arraystretch}{1}
\resizebox{0.98\textwidth}{!}{%
\begin{tabular}{l|cccc|ccc}
\toprule
\multicolumn{1}{c|}{\multirow{2}{*}[-2.7pt]{Method}} & \multicolumn{4}{c|}{VBench} & \multicolumn{3}{c}{Camera Pose Accuracy} \\
\cmidrule(lr){2-5}\cmidrule(lr){6-8}
& \shortstack{Subj. Consist.$\uparrow$} & \shortstack{Back. Consist.$\uparrow$} & \shortstack{Temp. Flick.$\uparrow$} & \shortstack{Motion Smooth.$\uparrow$} & ATE$\downarrow$ & RPE-t$\downarrow$ & RPE-r ($^\circ$)$\downarrow$ \\
\midrule
NeoVerse$+$~\cite{yang2026neoverseenhancing4dworld} & 58.37 & 79.59 & 90.60 & 90.49 & \textbf{0.0512} & 0.1158 & 2.458 \\
C4G$+$~\cite{kim2026learningglobalmotioncompact} & 64.28 & 86.20 & 93.46 & 93.27 & 0.2704 & 0.2631 & 3.218 \\
\midrule
w/o recon. fb. & \underline{77.71} & \underline{89.58} & \underline{95.88} & \underline{97.76} & 0.07253 & \underline{0.07336} & \underline{1.702} \\
\textbf{Ours} & \textbf{81.07} & \textbf{90.08} & \textbf{96.10} & \textbf{97.98} & \underline{0.06429} & \textbf{0.06624} & \textbf{0.945} \\
\bottomrule
\end{tabular}%
}
\end{table*}

%% file: tables/reconstruction_feedback_ablation.tex
\begin{table*}[t]
\centering
\caption{\textbf{Ablations on generation and reconstruction.}
For generation, we evaluate the direct RGB prediction after denoising, with or without reconstruction feedback.  
For reconstruction, we evaluate the final Gaussian renders with or without residual updates to attributes.}
\label{tab:reconstruction_feedback_ablation}
\small
\resizebox{0.95\textwidth}{!}{%
\begin{tabular}{l|ccc|ccc|ccc}
\toprule
\multicolumn{1}{c|}{\multirow{2}{*}[-2.7pt]{Setting}} &
\multicolumn{3}{c|}{DyCheck} & \multicolumn{3}{c|}{TUM-Dynamics} & \multicolumn{3}{c}{NVIDIA} \\
\cmidrule(lr){2-4}\cmidrule(lr){5-7}\cmidrule(lr){8-10}
& PSNR$\uparrow$ & SSIM$\uparrow$ & LPIPS$\downarrow$
& PSNR$\uparrow$ & SSIM$\uparrow$ & LPIPS$\downarrow$
& PSNR$\uparrow$ & SSIM$\uparrow$ & LPIPS$\downarrow$ \\
\midrule
\multicolumn{10}{l}{\textit{Generation}} \\
w/o reconstruction feedback & 24.19 & 0.6276 & 0.3450 & 20.16 & 0.6542 & 0.3272 & 18.69 & 0.3714 & 0.4260 \\
w/ reconstruction feedback & \textbf{24.86} & \textbf{0.6617} & \textbf{0.3251}
& \textbf{21.06} & \textbf{0.6905} & \textbf{0.2977}
& \textbf{18.99} & \textbf{0.3849} & \textbf{0.4032} \\
\midrule
\multicolumn{10}{l}{\textit{Reconstruction}} \\
w/o attribute residuals & 22.32 & 0.6543 & 0.2146
& 20.07 & 0.6593 & 0.2474
& 17.35 & 0.3428 & \textbf{0.3997} \\
Full model & \textbf{23.84} & \textbf{0.6776} & \textbf{0.2142}
& \textbf{20.68} & \textbf{0.6848} & \textbf{0.2468}
& \textbf{19.46} & \textbf{0.3481} & 0.4006 \\
\bottomrule
\end{tabular}%
}
\end{table*}

%% file: sec/5_conclusion.tex
\section{Conclusion}
\label{sec:conclusion}
We presented PixWorld4D, a unified framework for video generation and 4D reconstruction in pixel space.
Our Gaussian transport mechanism combines generated optical flow with reconstructed depth to model scene motion, while updating Gaussian attributes to accommodate changes in geometry and appearance.
The resulting renderings receive generative supervision during training and guide video denoising at inference, coupling generated motion with an explicit dynamic scene representation.
Experiments on dynamic view synthesis, point tracking, and video quality demonstrate the effectiveness of our framework and the complementary benefits of generation and reconstruction. 

\vspace{1mm}
\noindent\textbf{Limitations and future work.}
PixWorld4D currently assumes known camera parameters for all frames.
Our training captions describe the scene's appearance and environment, and we use sparse observed frames to constrain motion.
We aim to scale up training using videos with optical flow and accurate motion captions to explore joint video generation and 4D reconstruction from text, with or without a reference image.

%% file: sec/X_suppl.tex
\clearpage
\maketitlesupplementary
\appendix
\setcounter{table}{0}
\renewcommand{\thetable}{S.\arabic{table}}
\renewcommand{\theHtable}{supp.\arabic{table}}
\setcounter{figure}{0}
\renewcommand{\thefigure}{S.\arabic{figure}}
\renewcommand{\theHfigure}{supp.\arabic{figure}}

\section{Overview}
\label{sec:supp_overview}

\Cref{sec:supp_license} provides license information.
In \cref{sec:supp_implementation}, we describe the training configuration and datasets.
Our ablations examine the effect of LoRA in the middle Transformer blocks (\cref{sec:supp_lora}) and compare optical flow representations (\cref{sec:supp_flow_generation}).
\Cref{sec:supp_backward_transport} explains how we compute inverse correspondences for backward Gaussian transport and illustrates how forward and backward transport complement each other.
In \cref{sec:supp_jumping}, we report additional cross-view results on NVIDIA Dynamic.
In \cref{sec:supp_dycheck_stride}, we evaluate novel-view synthesis on DyCheck with a larger input frame stride.
We discuss the motion representation in \cref{sec:supp_motion_questions} and present qualitative cross-camera comparisons in \cref{sec:supp_cross_camera_qualitative}.
We also provide supplementary videos (see the accompanying HTML file).

\section{License Information}
\label{sec:supp_license}
{\urlstyle{same}%
This work uses Dynamic Replica from the DynamicStereo project
(\url{https://dynamic-stereo.github.io/}), MPI Sintel
(\url{https://sintel.is.tuebingen.mpg.de/}), and Virtual KITTI~2
(\url{https://europe.naverlabs.com/proxy-virtual-worlds-vkitti-2/}).
The authors confirm that they used these datasets solely for academic research and did not use them for any commercial activity.\par}

\section{Implementation Details}
\label{sec:supp_implementation}

\input{tables/supp_training_data}
\input{tables/supp_lora_ablation}

\subsection{Training Details.}
We initialize PixWorld4D from the Wan2.2-TI2V-5B checkpoint.
We train for 60,000 steps with a per-GPU batch size of 2 and a global batch size of 64.
During training, we maintain an exponential moving average (EMA) of the model parameters with a decay rate of $0.999$.
We linearly warm up the learning rate to $10^{-5}$ over the first 1,000 updates and then decay it to $10^{-6}$ following a cosine schedule.
To normalize scene scale, we use the first-frame camera as the reference coordinate frame and back-project valid depth pixels from the conditioning frames to obtain 3D points.
We divide camera translations and depths by the mean distance from these points to the reference camera center.

\subsection{Training Data.}
\cref{tab:supp_training_data} summarizes the training datasets.
During training, we sample from each dataset with equal probability.

\section{Additional Ablation Studies}
\label{sec:supp_ablations}

\input{tables/supp_flow_representation}

\begin{figure*}[!t]
  \centering
  \includegraphics[width=0.8\textwidth]{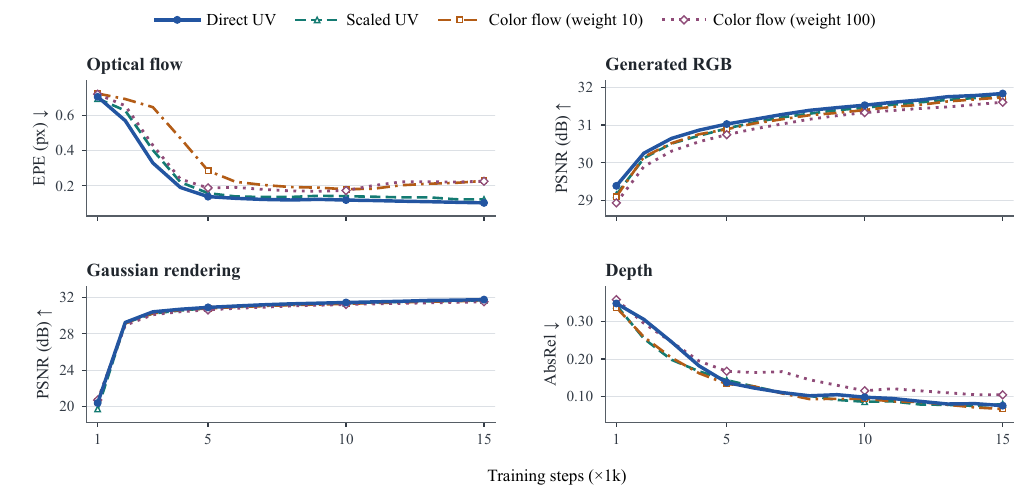}
  \caption{\textbf{Validation curves for the optical-flow representation ablation on Dynamic Replica.} We evaluate at 1,000-step intervals. At 15,000 steps, Direct UV achieves the lowest flow EPE and the highest PSNR for both generated RGB frames and Gaussian renderings.}
  \label{fig:supp_flow_representation_curves}
\end{figure*}

\subsection{Middle-block LoRA Ablation}
\label{sec:supp_lora}
We use Wan2.2-TI2V-5B as the video generation backbone. The original PixWorld fine-tuning strategy~\cite{gao2026pixworldunifying3dscene} fully updates the first and last five Transformer blocks and freezes the middle 20 blocks.
PixWorld4D likewise fully fine-tunes the first and last five Transformer blocks.
In the middle 20 blocks, we keep the base weights frozen and additionally train rank-32 LoRA adapters on the self-attention and cross-attention projections.
We compare this strategy with the original setup to measure the effect of adapting the middle blocks.
Both variants train on Dynamic Replica for 20,000 steps, and we evaluate their EMA weights on the same fixed validation windows.

As shown in \cref{tab:supp_lora_ablation}, LoRA improves all nine validation metrics after the same number of updates.
It raises the PSNR of generated RGB frames and Gaussian renderings by 0.379 and 0.367\,dB, respectively, and lowers optical-flow EPE from 0.1124 to 0.0967\,px, a relative reduction of 14.0\%.
These results show that adapting the middle blocks with LoRA benefits both video generation and 4D reconstruction.

\subsection{Optical Flow Representation}
\label{sec:supp_flow_generation}

We represent pixel displacements $(u,v)$ as a two-channel flow state $x_0=(u,v)/D$, where $D=\sqrt{H^2+W^2}$ is the image diagonal.
At the same noise level, normalized flow can have a lower signal-to-noise ratio than RGB, particularly for small displacements.
To reduce this imbalance in joint generation, we initially explored increasing the flow signal-to-noise ratio.
The noised UV state is
\[
  x_\sigma=(1-\sigma)x_0+\sigma c\,\epsilon,
  \qquad \epsilon\sim\mathcal{N}(0,I),
\]
where $\sigma$ controls the interpolation between clean flow and Gaussian noise and $c$ scales the noise standard deviation.
At a fixed $\sigma$, multiplying the clean UV state by $1/0.15$ or reducing $c$ from $1$ to $0.15$ increases the nominal signal-to-noise ratio.

VideoJAM~\cite{pmlr-v267-chefer25a} encodes flow as RGB to reuse its video temporal autoencoder.
We compare direct UV prediction with a similar color encoding, in which hue represents motion direction and saturation represents normalized displacement magnitude.
We decode color predictions to pixel displacements and report endpoint error (EPE) in pixels for all variants.

We train each variant in \cref{tab:supp_flow_representation} on Dynamic Replica for 15,000 steps and evaluate its EMA weights on the same fixed validation windows.
Direct UV achieves the lowest EPE of 0.1037\,px.
Scaled UV reaches 0.1238\,px, while color-coded flow reaches 0.2285\,px and 0.2265\,px with loss weights of 10 and 100, respectively.
Scaled UV uses $0.15D$ as the normalization divisor.
In a separate reduced-noise run, setting $c=0.15$ increased validation EPE at 1,000 steps from 0.7059\,px to 0.7451\,px.
Based on this early result, we stopped the run at approximately 1,300 steps.

Color-coded flow with weight 10 achieves the lowest depth AbsRel and scene-normalized depth RMSE.
Direct UV has slightly higher depth errors than this variant, but substantially lower flow EPE.
\cref{fig:supp_flow_representation_curves} shows the validation curves for flow EPE, generated RGB PSNR, Gaussian rendering PSNR, and depth AbsRel.

We initially expected a higher flow signal-to-noise ratio to improve flow accuracy.
Surprisingly, the original Direct UV setting with image-diagonal normalization and $c=1$ achieves the lowest flow EPE in \cref{tab:supp_flow_representation}.
We therefore retain this setting.

\raggedbottom
\begin{figure*}[!t]
  \centering
  \includegraphics[width=\linewidth]{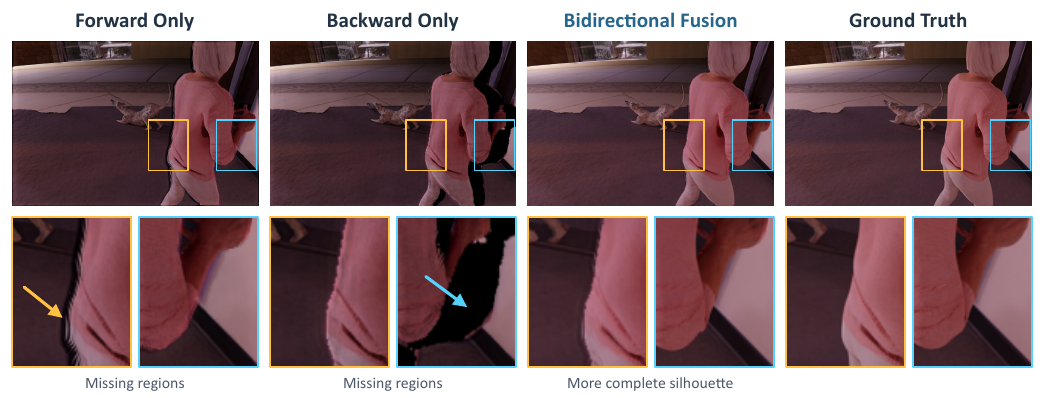}
  \caption{\textbf{Qualitative comparison of Gaussian transport directions.} The arrows mark regions missing from the forward-only and backward-only renderings. Bidirectional fusion combines Gaussians from both observed frames to recover a more complete silhouette.}
  \label{fig:supp_bidirectional_transport}
\end{figure*}
\newpage
\section{Inverse Correspondences for Backward Gaussian Transport}
\label{sec:supp_backward_transport}

As described in Sec.~\mainpaperref{sec:method_transport}{3.2} of the main paper, we transport Gaussians to the target time $t$ from the nearest earlier and later observations, using composed forward flow for $s^-$ and inverse correspondences for $s^+$.
For the later observed frame $s^+$, we first compose the refined forward flow from the target frame $t$ to $s^+$ using Eq.~(\mainpaperref{eq:flow_composition}{8}) of the main paper.
We bilinearly splat each target-frame pixel coordinate $\mathbf p_t$ onto the four pixels in $s^+$ that surround its mapped location $\Phi_{t\rightarrow s^+}(\mathbf p_t)$.
At each pixel in $s^+$, the weighted average of the accumulated target-frame coordinates approximates the inverse mapping $\Phi_{t\rightarrow s^+}^{-1}$.

We reject inverse correspondences with insufficient accumulated weight, excessive spread among the contributing target coordinates, or large forward reprojection errors.
For each remaining correspondence, we unproject the recovered target pixel as in Eq.~(\mainpaperref{eq:transport_position}{9}) of the main paper to obtain the transported Gaussian center and sample the corresponding features for the attribute update in Eq.~(\mainpaperref{eq:attribute_update}{7}).

\cref{fig:supp_bidirectional_transport} compares forward-only and backward-only transport with bidirectional fusion.
The two transport directions leave gaps in different regions, and fusing their Gaussians recovers a more complete silhouette in the highlighted areas.
This comparison illustrates why both transport directions are needed to improve coverage at the target time.

\newpage
\input{tables/supp_jumping}
\section{Sparse-Frame Cross-View Evaluation on NVIDIA Dynamic}
\label{sec:supp_jumping}

\paragraph{Evaluation setting.}
In Sec.~\mainpaperref{sec:novel_view_synthesis}{4.2} of the main paper, we evaluate novel-view synthesis on NVIDIA Dynamic. We cycle through cameras over time, using even-indexed frames as input and evaluating renderings at odd-indexed timestamps.
Here, we additionally evaluate cross-view synthesis at both observed and unobserved times using sparse observations from a single input camera.
Using the same dataset, we reconstruct 3D Gaussians at all timestamps from real RGB images captured by camera 0 at even timestamps.
We render the reconstructed Gaussians from cameras 1--11 to evaluate novel-view synthesis.

\paragraph{Results.}
PixWorld4D outperforms all baselines in PSNR, SSIM, and LPIPS for both novel-view synthesis at observed times and joint novel-time and novel-view synthesis.
These results show that PixWorld4D can reconstruct dynamic scenes from sparse single-camera observations and render them accurately from novel viewpoints, including at unobserved times.
The results are reported in~\cref{tab:supp_jumping}.

\newpage
\input{tables/supp_dycheck_stride}
\section{DyCheck Evaluation with a Larger Frame Stride}
\label{sec:supp_dycheck_stride}

In Sec.~\mainpaperref{sec:novel_view_synthesis}{4.2} of the main paper, we follow prior work~\cite{kim2026learningglobalmotioncompact} and sample input frames on DyCheck with a stride of two.
Here, we increase the input stride to five, leaving four unobserved frames between consecutive observations, to evaluate novel-view synthesis with sparser temporal observations.

\paragraph{Results.}
At an input frame stride of five, PixWorld4D achieves the highest PSNR and SSIM and the second-lowest LPIPS, as shown in \cref{tab:supp_dycheck_stride}.
These results indicate that PixWorld4D is robust to sparser temporal observations.
The video generation backbone provides a temporal prior for synthesizing intermediate motion between widely spaced observed frames.

\clearpage
\noindent\begin{minipage}{\columnwidth}
\section{Discussion}
\label{sec:supp_motion_questions}

\noindent\textbf{Question 1. Why not generate scene flow directly?}

Our model generates video in pixel space, making optical flow a natural representation of the motion it synthesizes.
Optical flow specifies where a pixel in one frame moves in the next.
Given the camera parameters and the predicted depths at both locations, we can unproject the corresponding pixels and recover their 3D displacement.
\end{minipage}

We also explored direct scene-flow prediction on Dynamic Replica.
In this pilot experiment, the training L1 loss on 3D displacement showed no sustained decrease over roughly 20k steps (\cref{fig:supp_direct_displacement}).
The validation metrics also showed no consistent improvement.
We therefore generate optical flow and use the discrepancy between the recovered 3D displacement and ground-truth scene flow as a regularization term.
Whether the observed training behavior depends on our JiT-style architecture~\cite{li2026basicsletdenoisinggenerative} remains an interesting question for future work.

\begin{center}
\begin{minipage}{\columnwidth}
  \centering
  \includegraphics[width=\linewidth]{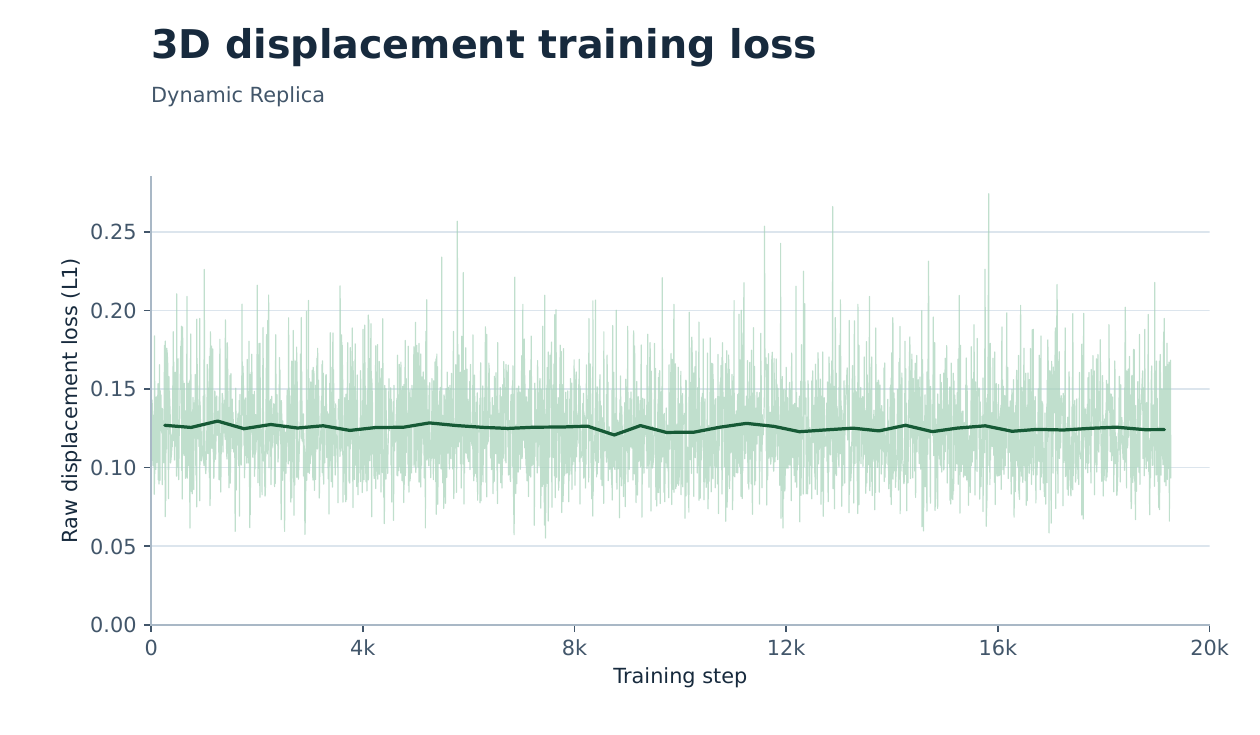}
  \captionsetup{hypcap=false}
  \captionof{figure}{\textbf{Direct scene-flow prediction on Dynamic Replica.} The light curve shows the per-step L1 training loss on 3D displacement, and the dark curve shows its trend.}
  \label{fig:supp_direct_displacement}
\end{minipage}
\end{center}

\newpage
\noindent\textbf{Question 2. Can we predict Gaussians directly for each unobserved frame without transport?}

Yes. The Gaussian head (Sec.~\mainpaperref{sec:method_shared}{3.1} of the main paper) can predict a set of 3D Gaussians for each unobserved frame, which can be rendered using Gaussian splatting~\cite{kerbl20233dgaussiansplattingrealtime}.
Our goal in 4D reconstruction is to explicitly model how Gaussians from sparse observations move over time.
Per-frame prediction estimates a separate set of Gaussians at each timestamp and leaves their motion across time implicit.
This falls short of our goal of explicitly reconstructing Gaussian motion in 4D.
Gaussian transport uses optical-flow correspondences and predicted depth to explicitly move Gaussians from observed frames to the target time and enable the resulting renderings to guide video denoising at inference.

We also explored applying a Gaussian rendering loss to the Gaussian head's predictions for each frame.
As shown in \cref{fig:supp_per_frame_gaussians}, direct renderings of these per-frame Gaussians can look overly smooth and lose fine texture details, much like the directly generated RGB frames discussed in Sec.~\mainpaperref{sec:method_training}{3.3} of the main paper.
Gaussian transport helps preserve fine texture details from the observed frames in the target-time rendering.

\begin{center}
\begin{minipage}{\columnwidth}
  \centering
  \includegraphics[width=\linewidth]{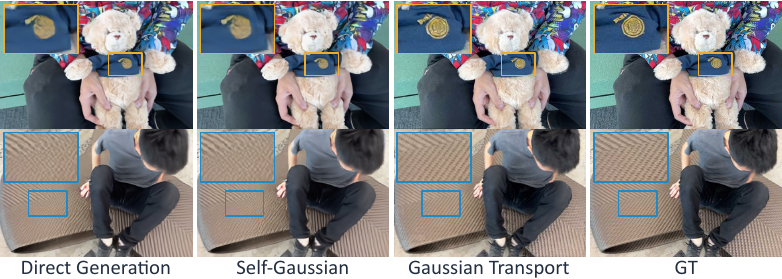}
  \captionsetup{hypcap=false}
  \captionof{figure}{\textbf{Direct per-frame Gaussian prediction and Gaussian transport.} From left to right, we show directly generated RGB, renders of per-frame Gaussians (Self-Gaussian), Gaussian transport, and ground truth. Insets magnify the marked regions.}
  \label{fig:supp_per_frame_gaussians}
\end{minipage}
\end{center}

\onecolumn
\section{Qualitative Cross-Camera Results}
\label{sec:supp_cross_camera_qualitative}

\cref{fig:supp_cross_camera_qualitative} presents qualitative comparisons for the cross-camera evaluation in Sec.~\mainpaperref{sec:novel_view_synthesis}{4.2} of the main paper. The renderings use observations from one camera and are compared with ground-truth images from a second camera. In the examples shown, PixWorld4D produces the most faithful renderings overall.

\begin{center}
  \centering
  \includegraphics[width=\linewidth]{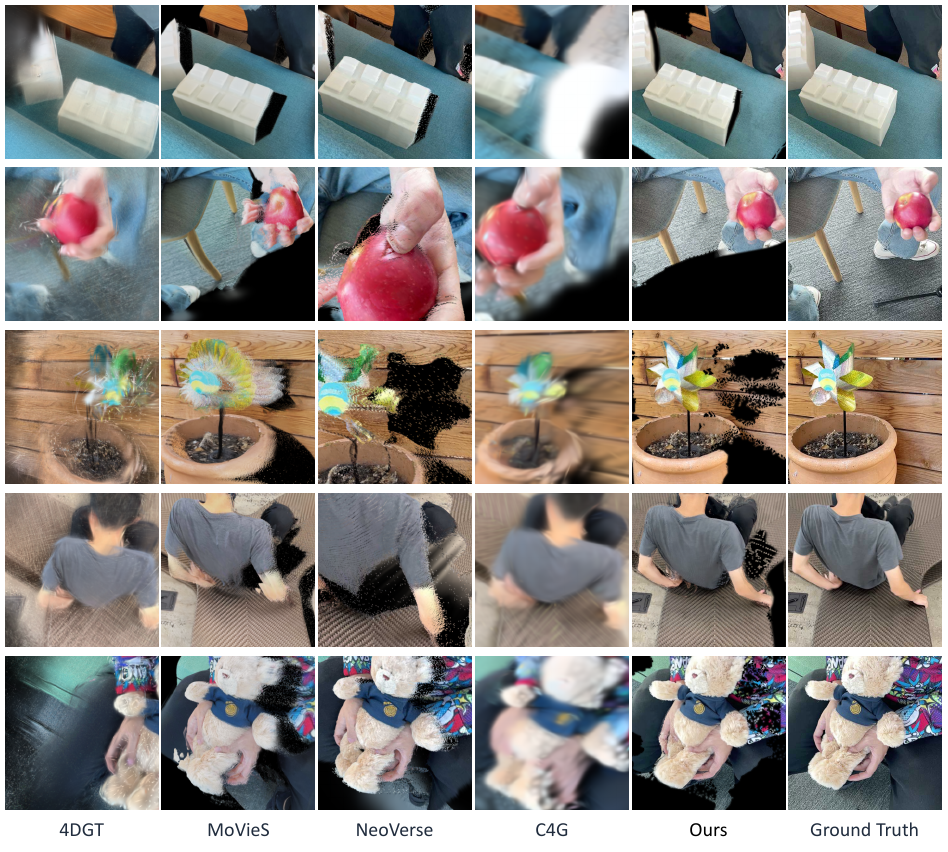}
  \captionsetup{hypcap=false}
  \captionof{figure}{\textbf{Qualitative comparison of cross-camera novel-view synthesis.} Each row shows a different scene. The rightmost column shows the ground-truth image from the target camera.}
  \label{fig:supp_cross_camera_qualitative}
\end{center}

%% file: tables/supp_training_data.tex
\begin{table*}[!b]
\centering
\caption{\textbf{We train PixWorld4D at scale on six datasets from diverse sources.} }
\label{tab:supp_training_data}
\small
\newcommand{\dataCheck}{\textcolor[RGB]{0,195,0}{\ding{52}}}
\newcommand{\dataCross}{\textcolor[RGB]{204,0,0}{\ding{56}}}
\resizebox{0.9\textwidth}{!}{%
\begin{tabular}{@{}lccccrrr@{}}
\toprule
Dataset & Dynamic? & Depth? & Flow? & Real? & Scene groups & Sequences & \#Frames \\
\midrule
Dynamic Replica~\cite{karaev2023dynamicstereo} & \dataCheck & \dataCheck & \dataCheck & \dataCross & 483 & 483 & 144,900 \\
TartanAir V1~\cite{tartanair2020iros} & \dataCheck & \dataCheck & \dataCheck & \dataCross & 18 & 369 & 306,637 \\
Spring~\cite{mehl2023spring} & \dataCheck & \dataCheck & \dataCheck & \dataCross & 35 & 35 & 9,936 \\
MPI Sintel~\cite{Butler:ECCV:2012} & \dataCheck & \dataCheck & \dataCheck & \dataCross & 10 & 22 & 1,044 \\
MOVi-F~\cite{greff2022kubric} & \dataCheck & \dataCheck & \dataCheck & \dataCross & 5,736 & 5,736 & 137,664 \\
Virtual KITTI 2~\cite{cabon2020vkitti2,gaidon2016virtual} & \dataCheck & \dataCheck & \dataCheck & \dataCross & 5 & 50 & 42,520 \\
\midrule
\textbf{Total} & & & & & \textbf{6,287} & \textbf{6,695} & \textbf{642,701} \\
\bottomrule
\end{tabular}%
}
\end{table*}

%% file: tables/supp_lora_ablation.tex
\begin{table*}[!t]
\centering
\caption{\textbf{Ablation of LoRA in the middle 20 Transformer blocks.} Both variants train for 20,000 steps on Dynamic Replica and are evaluated on the same fixed validation windows.}
\label{tab:supp_lora_ablation}
\small
\resizebox{\textwidth}{!}{%
\begin{tabular}{lccccccccc}
\toprule
\multirow{2}{*}[-2pt]{Setting} & \multicolumn{3}{c}{Generated RGB} & \multicolumn{3}{c}{Gaussian rendering}
& \multicolumn{1}{c}{Optical flow} & \multicolumn{2}{c}{Depth} \\
\cmidrule(lr){2-4}\cmidrule(lr){5-7}\cmidrule(lr){8-8}\cmidrule(lr){9-10}
& PSNR $\uparrow$ & SSIM $\uparrow$ & LPIPS $\downarrow$
& PSNR $\uparrow$ & SSIM $\uparrow$ & LPIPS $\downarrow$
& EPE (px) $\downarrow$ & AbsRel $\downarrow$ & RMSE $\downarrow$ \\
\midrule
Frozen middle blocks & 31.69 & 0.8932 & 0.2120 & 31.63 & 0.8925 & 0.2164 & 0.1124 & 0.0690 & 0.0971 \\
Rank-32 LoRA & \textbf{32.07} & \textbf{0.8979} & \textbf{0.2077}
& \textbf{32.00} & \textbf{0.8972} & \textbf{0.2113}
& \textbf{0.0967} & \textbf{0.0670} & \textbf{0.0961} \\
\bottomrule
\end{tabular}%
}
\end{table*}

%% file: tables/supp_flow_representation.tex
\begin{table*}[!t]
\centering
\caption{\textbf{Comparison of optical flow representations.}}
\label{tab:supp_flow_representation}
\small
\resizebox{\textwidth}{!}{%
\begin{tabular}{lccccccccc}
\toprule
\multirow{2}{*}[-3pt]{Method} & \multicolumn{1}{c}{Optical flow} & \multicolumn{3}{c}{Generated RGB}
& \multicolumn{3}{c}{Gaussian rendering} & \multicolumn{2}{c}{Depth} \\
\cmidrule(lr){2-2}\cmidrule(lr){3-5}\cmidrule(lr){6-8}\cmidrule(lr){9-10}
& EPE (px) $\downarrow$
& PSNR $\uparrow$ & SSIM $\uparrow$ & LPIPS $\downarrow$
& PSNR $\uparrow$ & SSIM $\uparrow$ & LPIPS $\downarrow$
& AbsRel $\downarrow$ & RMSE $\downarrow$ \\
\midrule
Color Flow (weight 10) & 0.2285 & 31.73 & 0.8935 & 0.2183 & 31.65 & 0.8925 & 0.2216 & \textbf{0.0670} & \textbf{0.0947} \\
Color Flow (weight 100) & 0.2265 & 31.60 & 0.8920 & 0.2172 & 31.52 & 0.8914 & 0.2226 & 0.1046 & 0.1158 \\
Scaled UV & 0.1238 & 31.77 & 0.8940 & 0.2154 & 31.68 & 0.8930 & 0.2190 & 0.0798 & 0.1069 \\
Direct UV & \textbf{0.1037} & \textbf{31.84} & \textbf{0.8947} & \textbf{0.2123}
& \textbf{31.76} & \textbf{0.8940} & \textbf{0.2168} & 0.0759 & 0.1050 \\
\bottomrule
\end{tabular}%
}
\end{table*}

%% file: tables/supp_jumping.tex
\begin{table*}[!t]
\centering
\caption{\textbf{Sparse-frame cross-view evaluation on the long NVIDIA Dynamic dataset.} Only camera-0 RGB images at even timestamps are observed. Even timestamps test novel views. Odd timestamps test both novel times and novel views.}
\label{tab:supp_jumping}
\small
\resizebox{0.95\textwidth}{!}{%
\begin{tabular}{l|ccc|ccc|ccc}
\toprule
\multirow{2}{*}[-3pt]{Method} & \multicolumn{3}{c|}{All} & \multicolumn{3}{c|}{Even}
& \multicolumn{3}{c}{Odd} \\
\cmidrule(lr){2-4}\cmidrule(lr){5-7}\cmidrule(lr){8-10}
& PSNR $\uparrow$ & SSIM $\uparrow$ & LPIPS $\downarrow$
& PSNR $\uparrow$ & SSIM $\uparrow$ & LPIPS $\downarrow$
& PSNR $\uparrow$ & SSIM $\uparrow$ & LPIPS $\downarrow$ \\
\midrule
MoVieS~\cite{lin2026moviesmotionaware4ddynamic} & 12.87 & 0.3007 & 0.5978 & 12.87 & 0.3006 & 0.5978 & 12.86 & 0.3008 & 0.5976 \\
NeoVerse~\cite{yang2026neoverseenhancing4dworld} & 11.65 & 0.2748 & 0.5449 & 10.83 & 0.2539 & 0.5531 & 12.55 & 0.2979 & 0.5359 \\
C4G~\cite{kim2026learningglobalmotioncompact} & 10.38 & 0.2125 & 0.6814 & 10.37 & 0.2120 & 0.6814 & 10.39 & 0.2130 & 0.6813 \\
4DGT~\cite{xu20254dgtlearning4dgaussian} & 7.50 & 0.0947 & 0.7244 & 7.50 & 0.0948 & 0.7244 & 7.50 & 0.0947 & 0.7244 \\
\midrule
Ours & \textbf{14.30} & \textbf{0.4097} & \textbf{0.4563} & \textbf{13.45} & \textbf{0.4970} & \textbf{0.3940} & \textbf{15.23} & \textbf{0.3138} & \textbf{0.5248} \\
\bottomrule
\end{tabular}
}
\end{table*}

%% file: tables/supp_dycheck_stride.tex
\medskip
\noindent\begin{minipage}{\columnwidth}
\centering
\captionsetup{hypcap=false}
\captionof{table}{\textbf{Novel-view synthesis on DyCheck with an input frame stride of five.}}
\label{tab:supp_dycheck_stride}
\small
\setlength{\tabcolsep}{4.5pt}
\begin{tabular}{lccc}
\toprule
Method & PSNR $\uparrow$ & SSIM $\uparrow$ & LPIPS $\downarrow$ \\
\midrule
\multicolumn{4}{l}{\textit{Feed-Forward 4D Reconstruction}} \\
4DGT~\cite{xu20254dgtlearning4dgaussian} & 16.79 & 0.4669 & 0.4412 \\
MoVieS~\cite{lin2026moviesmotionaware4ddynamic} & 20.66 & 0.5464 & \textbf{0.2606} \\
NeoVerse~\cite{yang2026neoverseenhancing4dworld} & 20.60 & 0.5629 & 0.3359 \\
AEON~\cite{zhang2026aeonunifyingvideo3d} (4DRM, GT pose) & 19.51 & 0.5107 & 0.4342 \\
C4G~\cite{kim2026learningglobalmotioncompact} & 21.39 & 0.5732 & 0.3263 \\
\midrule
\multicolumn{4}{l}{\textit{Generative Enhancement}} \\
NeoVerse~\cite{yang2026neoverseenhancing4dworld} & 18.55 & 0.4399 & 0.3431 \\
C4G~\cite{kim2026learningglobalmotioncompact} & 12.40 & 0.2407 & 0.5750 \\
\midrule
\textbf{Ours} & \textbf{21.44} & \textbf{0.5862} & 0.2803 \\
\bottomrule
\end{tabular}
\end{minipage}
\par